\documentclass[11pt]{article}

\PassOptionsToPackage{hyperfootnotes=false}{hyperref}
\usepackage[preprint]{acl}

\usepackage{times}
\usepackage{latexsym}

\usepackage[T1]{fontenc}

\usepackage[utf8]{inputenc}

\usepackage{microtype}

\usepackage{inconsolata}

\usepackage{amsmath}

\usepackage{graphicx}

\usepackage{multirow}

\usepackage[table]{xcolor}

\usepackage{booktabs}

\usepackage{caption}

\usepackage{pifont}

\title{APP-DetectLLM: Anti-Parallel Probability for Zero-Shot Detection of LLM-Generated Text}

\author{
    \textbf{Wenjun Peng}$^{1,2}$,
    \textbf{Fangfang Yuan}$^{1,2}$,
    \textbf{Yu Liu}$^{1,2}$,
    \textbf{Rushan Geng}$^{1,2}$ \\
    \textbf{Zhiwei Yang}$^{1,2}$,
    \textbf{Hongchao Wang}$^{1,2}$,
    \textbf{Cong Cao}$^{1,2}$,
    \textbf{Yanbing Liu}$^{1,2}$\thanks{Corresponding author.} \\[3pt]
    $^{1}$Institute of Information Engineering, Chinese Academy of Sciences, Beijing, China \\
    $^{2}$School of Cyber Security, University of Chinese Academy of Sciences, Beijing, China
}

\begin{document}
\maketitle
\begin{abstract}
    Large language models (LLMs) can generate text that closely resembles human-written text, highlighting the need for reliable detection of LLM-generated text. However, existing probability-based zero-shot detectors rely on prefix-conditioned token probabilities, which exhibit systematic positional variation and fail to capture complementary information from subsequent context. To address this limitation, we propose APP-DetectLLM, a zero-shot detection method based on Anti-Parallel Probability (APP). Specifically, APP-DetectLLM selectively integrates suffix-conditioned probabilities into forward probability estimates through conditional probability fusion and employs LogRank-based reweighting to emphasize tokens with consistent rankings in both directions. Extensive experiments show that APP-DetectLLM outperforms the strongest baseline by 2.61 and 4.45 percentage points in overall AUROC on HART and DetectRL, respectively, while maintaining robust detection performance across various scenarios.
\end{abstract}

\section{Introduction}

    Large language models (LLMs) have advanced rapidly in recent years, demonstrating remarkable generation capabilities across a wide range of domains \cite{brown2020language,peng2023impact}. While their fluent and high-quality text generation can substantially enhance productivity, it also introduces various societal risks, including threats to research integrity, content forgery, and intellectual property \cite{eke2023chatgpt,pudasaini2025survey,yang2026challenge}. As LLMs continue to evolve at an unprecedented pace, their generated text increasingly resembles human-written text, highlighting the need for more effective and reliable detection methods to ensure the appropriate use of LLMs.

    \begin{figure}[t]
    \centering
    \includegraphics[width=\linewidth]{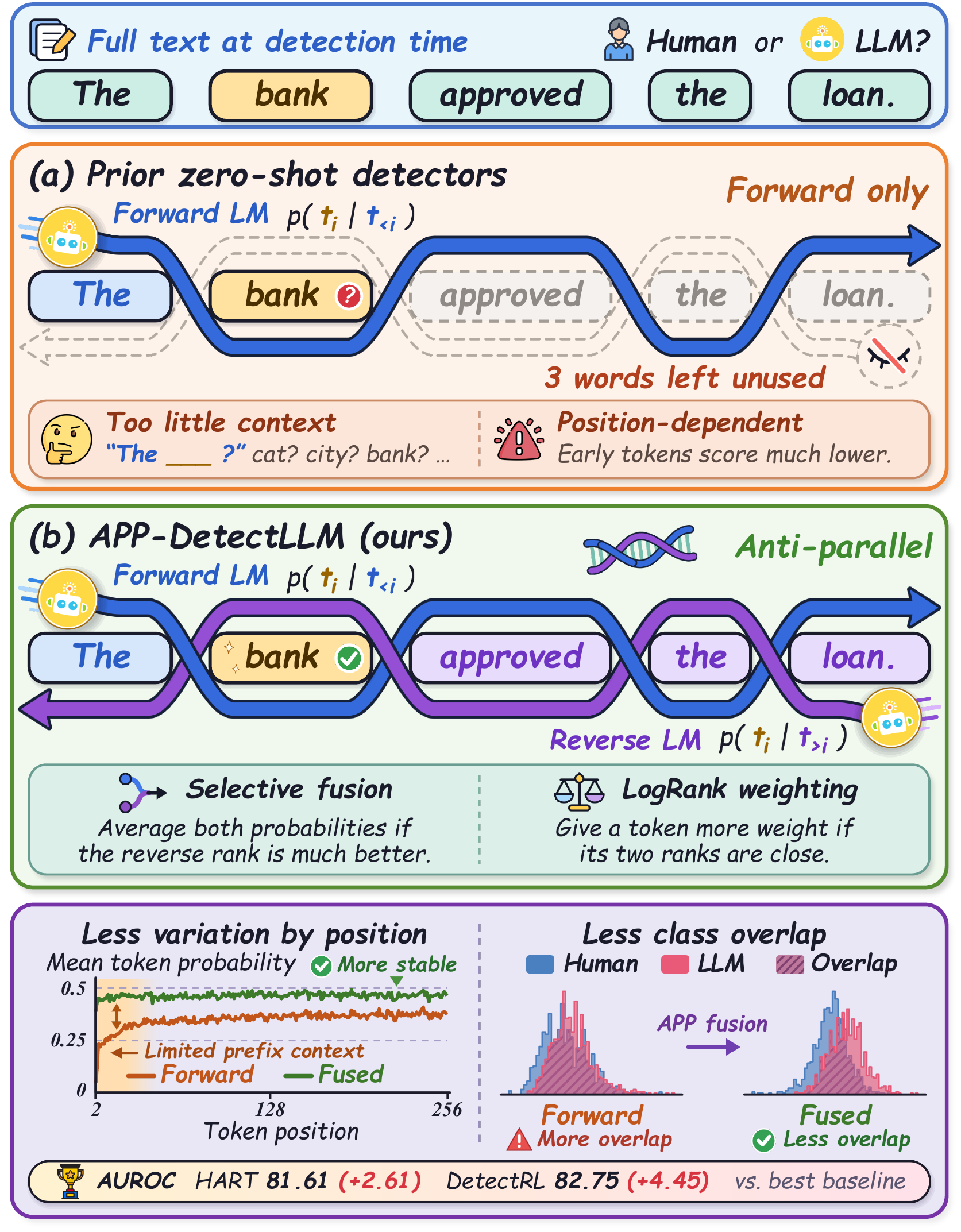}
    \caption{Motivation for APP-DetectLLM. Across 2,000 texts, incorporating subsequent context reduces positional variation in mean token probabilities (bottom left) and distributional overlap between human-written and LLM-generated texts (bottom right).}
    \label{fig:probability_analysis}
\end{figure}
    
    Existing approaches to LLM-generated text detection can be broadly divided into two categories: supervised detectors and zero-shot detectors. Supervised detectors typically train deep models on large-scale labeled datasets and learn implicit feature representations to distinguish between human-written and LLM-generated text. However, their effectiveness relies heavily on the quality of training data, and their generalization to text from unseen domains often remains challenging. In contrast, zero-shot detection methods require no task-specific training. Instead, they typically employ surrogate language models to extract statistical probability features from tokens for discrimination, allowing them to generalize across domains more effectively. Consequently, zero-shot approaches have become increasingly prominent in current research \cite{su2023detectllm}.

    However, existing zero-shot detection methods construct their detection metrics primarily from prefix-conditioned probabilities, where the probability of each token is estimated solely from its preceding context. Although such probabilities are valid under their corresponding prefix contexts, they do not fully capture the token probability under the complete sequence context, which also contains relevant information from subsequent tokens. Consequently, the resulting token-level statistics may be to some extent influenced by the amount of preceding context available at different positions. As illustrated in Figure~\ref{fig:probability_analysis} (bottom left), across 2,000 text samples, the average forward probability varies systematically across token positions, with lower values observed near the beginning of the sequence. This pattern suggests that prefix-conditioned estimates may exhibit position-dependent behavior, motivating us to investigate whether information from subsequent context can provide a useful complement to forward probability estimation.
    
    Our inspiration comes from the anti-parallel structure of double-stranded DNA, in which the two strands are oriented in opposite directions while encoding complementary representations of the same genetic information. Inspired by this structural principle, we introduce a reverse view of token probability estimation. Specifically, we employ a reverse language model, LEDOM \cite{yin2026ledom}, to estimate suffix-conditioned probabilities from the succeeding context of each token. These reverse probabilities complement conventional forward probabilities by incorporating contextual information unavailable to prefix-only models. As shown in Figure~\ref{fig:probability_analysis}, fusing information from both directions yields more stable probability distributions across token positions and improves the separation between human-written and LLM-generated text. These observations motivate the use of bidirectional contextual information to mitigate positional bias and enhance the discriminative power of zero-shot detection.
    
    Building on these findings, we propose APP-DetectLLM, a zero-shot detection method built upon \textbf{A}nti-\textbf{P}arallel \textbf{P}robability (\textbf{APP}). Given an input text, APP-DetectLLM first aligns the forward and reverse token sequences through the maximum overlap principle. It then performs conditional probability fusion to integrate reverse-context information into forward token probability estimates. Subsequently, LogRank-based reweighting adjusts token contributions according to the discrepancy between forward and reverse token rankings, emphasizing tokens that exhibit consistent predictability from both directions. Finally, the resulting token-level scores are aggregated into a text-level score for distinguishing LLM-generated text from human-written text. By integrating bidirectional contextual evidence with token-level ranking information, APP-DetectLLM enables a more reliable assessment of token-level characteristics.
    
    We conduct extensive experiments on the HART and DetectRL benchmarks, comparing APP-DetectLLM with existing zero-shot detection methods. We further evaluate its robustness under different text attacks, input lengths, and surrogate language model configurations. The results demonstrate the effectiveness of APP-DetectLLM across the evaluated benchmarks and settings, supporting the use of complementary reverse-context information for zero-shot detection. Our main contributions are summarized as follows:
    \begin{itemize}
        \item We investigate the position-dependent behavior of forward token probabilities in zero-shot detection and motivate the use of complementary reverse-context information.
        \item Inspired by the anti-parallel structure of DNA, we propose APP-DetectLLM, a novel zero-shot detection method that integrates bidirectional probabilities to exploit their complementary information for improved detection.
        \item Extensive experiments on HART and DetectRL demonstrate the effectiveness of APP-DetectLLM. Further evaluations across text attacks, input lengths, and surrogate language model configurations examine its robustness under diverse detection settings.
    \end{itemize}

    \begin{figure*}
        \centering
        \includegraphics[width=\linewidth]{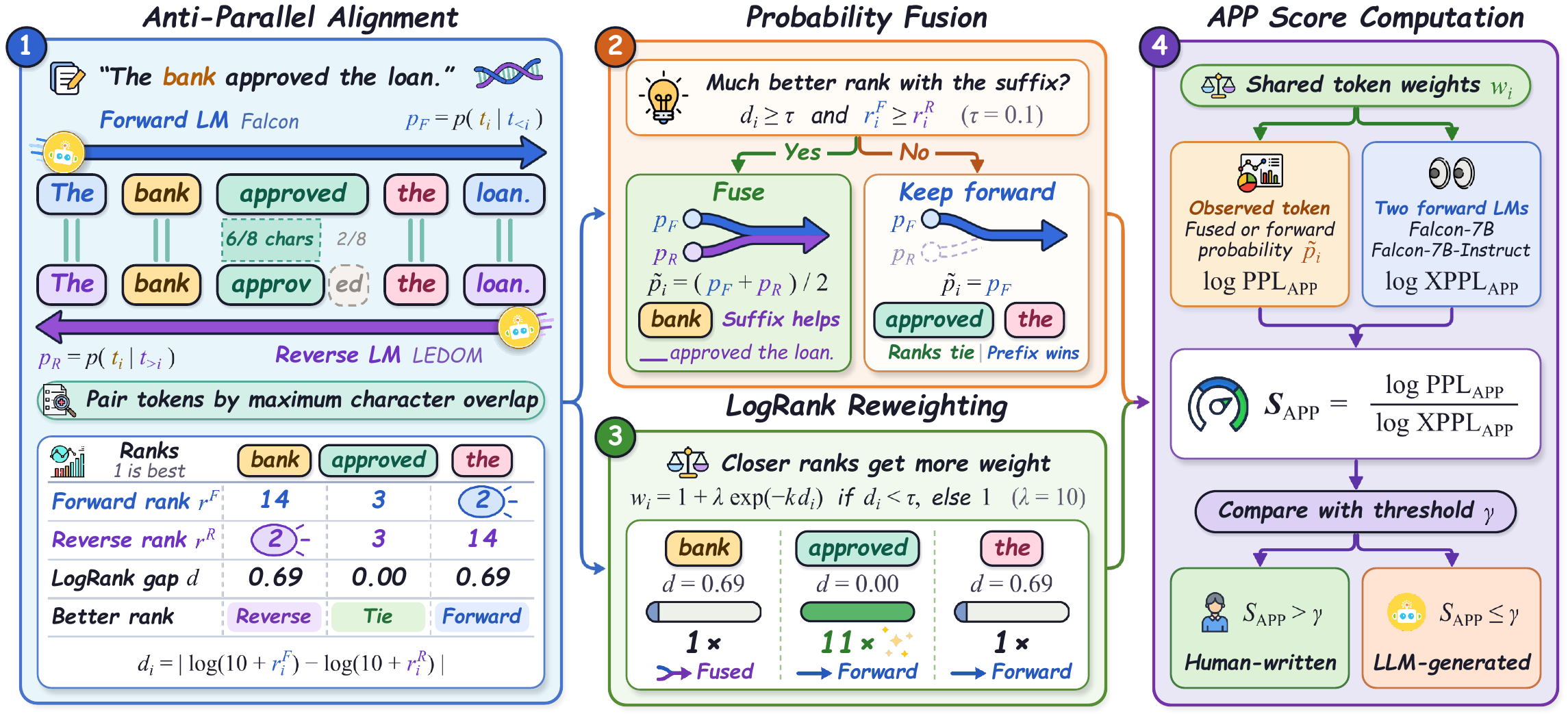}
        \caption{Overview of APP-DetectLLM. After token alignment, conditional probability fusion incorporates reverse probabilities, while LogRank reweighting emphasizes tokens with consistent bidirectional rankings. The resulting probabilities and weights are used to compute the final detection score. Token splits and ranks are illustrative.}
        \label{fig: Overview of APP-DetectLLM}
    \end{figure*}

\section{Related Work}
    \paragraph{Supervised Detectors} rely on training classifiers on large-scale datasets or fine-tuning deep models with labeled data. An early method, OpenAI-Det \cite{solaiman2019release}, employed RoBERTa-based model \cite{liu2019roberta} for training text classifiers. RADAR \cite{hu2023radar} employs a PPO-based adversarial training method to enhance the robustness of detectors against attacked text. ImBD \cite{chen2025imitate} uses a DPO algorithm to align the proxy model with LLM-revised text, calculating a statistical score to classify the text. BiScope \cite{guo2024biscope} extracts statistical features from pre-trained LM for binary classifier training. Although these detectors achieve excellent performance on their training domain, they often suffer from sharp degradation under distribution shifts \cite{uchendu2020authorship}. Consequently, researchers tend to focus on developing more universally applicable zero-shot detectors.

    \paragraph{Zero-Shot Detectors} identify LLM-generated text through statistical features derived from token-level generation probabilities. Early methods, including Likelihood \cite{hashimoto2019unifying}, LogRank \cite{gehrmann2019gltr}, Entropy \cite{ippolito2020automatic}, rely on basic statistical metrics, while LRR \cite{su2023detectllm} combines Likelihood and LogRank into a unified score. DetectGPT \cite{mitchell2023detectgpt} introduces perturbation-based curvature analysis, and Fast-DetectGPT \cite{bao2023fast} eliminates the perturbation step by directly estimating conditional probabilities. Binoculars \cite{hans2024spotting} detects generated text using the ratio of log-perplexity to cross-perplexity from paired surrogate models, while IRM \cite{liuzero} exploits probability differences before and after instruction tuning to derive implicit reward scores. More recently, NTS \cite{ma2026zero} introduces temperature sensitivity as an additional statistical signal for detection. However, none of these zero-shot detection methods exploit the complementary information provided by subsequent context, which we identify as an informative and valuable signal for improving the reliability of LLM-generated text detection.

\section{Methodology}
    \subsection{Preliminaries}
    PPL and XPPL are two of the most widely used probability-based metrics in zero-shot text detection. PPL measures the likelihood of an observed text sequence by evaluating the probability assigned to each token with a single language model, $M$, whereas XPPL characterizes the model's predictive uncertainty by comparing probability distributions from two models, $M$ and $\hat{M}$:

    \vspace{-14pt}
    \begin{equation}
    \bgroup\fontsize{8.5}{10}\selectfont
    \begin{gathered}
    \log \operatorname{PPL}(s)
    =
    -\frac{1}{L-1}
    \sum_{i=2}^{L}
    \log p_M(t_i\mid t_{<i}),
    \\
    \log \operatorname{XPPL}(s)
    =
    -\frac{1}{L-1}
    \sum_{i=2}^{L}
    \sum_{v\in\mathcal{V}}
    p_M(v\mid t_{<i})
    \log p_{\hat{M}}(v\mid t_{<i}).
    \label{eq:forward_xppl}
    \end{gathered}
    \egroup
    \end{equation}

    Despite their differences in formulation and model configuration, the two metrics are fundamentally rooted in forward probabilities. This unidirectional design leaves the contextual information from the opposite direction unutilized. To address this limitation, we introduce \textbf{Anti-Parallel Probability (APP)} and build \textbf{APP-DetectLLM} upon it. Specifically, APP supplements the conventional forward probability with an opposite reverse probability, thereby providing complementary information from the opposite direction. APP-DetectLLM then integrates this bidirectional signal to recalibrate and combine PPL and XPPL, enabling both metrics to capture a more complete contextual representation of the input text.

    \subsection{Overview of APP-DetectLLM}
    Figure \ref{fig: Overview of APP-DetectLLM} presents the overall workflow of APP-DetectLLM, which consists of four components:
    \paragraph{Component 1: Anti-Parallel Alignment.} Given an input text, we align the forward and reverse tokens to establish a consistent correspondence between the opposite probability representations.
    \paragraph{Component 2: Probability Fusion.} We fuse the forward and reverse probabilities when our predefined criteria indicate that the forward probability alone may provide insufficient information.
    \paragraph{Component 3: LogRank Reweighting.} We reweight each token according to the agreement between its forward and reverse LogRank, yielding a more reliable distribution of token weights.
    \paragraph{Component 4: APP Score Computation.} We incorporate the fused probabilities and token weights into PPL and XPPL, yielding the final APP detection score. This score is then compared against a preset threshold to determine the detection result.

    \subsection{Anti-Parallel Alignment}

    Given an input text $s$, APP-DetectLLM first obtains token-level probability information from both the forward and reverse models. The input is tokenized in two different ways, yielding two generally distinct token sequences: a forward sequence $\{t_i^F\}_{i=1}^{L}$ obtained by scanning the text from left to right, and a reverse sequence $\{t_i^R\}_{i=1}^{\hat{L}}$ obtained by scanning it from right to left.
    
    The forward model estimates the probability of each token conditioned on its
    preceding context:
    \vspace{-2pt}
    \begin{equation}
    \scalebox{0.95}{$
    p_F(t_i^F) = p(t_i^F \mid t_{<i}^F)
    $},
    \label{eq:app_forward_probability}
    \end{equation}

    \noindent where
    \vspace{-1pt}
    \begin{equation}
    \scalebox{0.95}{$
    t_{<i}^F 
    =
     [t_{1}^F , t_{2}^F , \ldots , t_{i-1}^F ]
    $}.
    \label{eq:app_prefix_context}
    \end{equation}
    
    In contrast, the reverse model estimates the probability conditioned on its subsequent context:
    \vspace{-2pt}
    \begin{equation}
    \scalebox{0.95}{$
    p_R(t_i^R) = p(t_i^R \mid t_{>i}^R)
    $},
    \label{eq:app_reverse_probability}
    \end{equation}
    
    \noindent where
    \vspace{-2pt}
    \begin{equation}
    \scalebox{0.95}{$
    t_{>i}^R 
    =
     [t_{i+1}^R , t_{i+2}^R , \ldots , t_{\hat{L}}^R ]
    $}.
    \label{eq:app_suffix_context}
    \end{equation}
    
    Since the forward and reverse models may employ different tokenizers, their tokenization results may not be identical. Therefore, token positions cannot be directly matched by their indices. We instead establish the correspondence between forward and reverse tokens according to their character spans. For each forward token $t_i^F$, its corresponding reverse token is determined by the maximum overlap between their character spans:
    \vspace{-2pt}
    \begin{equation}
    \scalebox{0.95}{$
    j^*
    =
    \arg\max_j
    \left|
    \operatorname{span}(t_i^F)
    \cap
    \operatorname{span}(t_j^R)
    \right|
    $}.
    \label{eq:token_alignment}
    \end{equation}
    
    After alignment, each token is associated with its forward and reverse probability ranks, denoted by $r_i^F$ and $r_i^R$, respectively. We then measure the discrepancy between the two directional ranks as
    \vspace{-2pt}
    \begin{equation}
    \scalebox{0.95}{$
    d_i
    =
    \left|
    \log(10+r_i^F)
    -
    \log(10+r_i^R)
    \right|
    $}.
    \label{eq:logrank_discrepancy}
    \end{equation}
    
    A smaller $d_i$ indicates stronger agreement between the
    forward and reverse predictions, whereas a larger value
    indicates greater directional discrepancy. The additive
    constant of 10 smooths the logarithmic transformation,
    reducing sensitivity to small rank differences among
    highly ranked tokens.

    \subsection{Probability Fusion}
    
    The forward probability alone can be unreliable for characterizing a token when the forward and reverse predictions disagree substantially and the reverse direction provides stronger evidence. We therefore introduce a conditional probability fusion mechanism based on the LogRank discrepancy and the relative ranking of the two directions. Specifically, probability fusion is performed when the LogRank discrepancy reaches or exceeds a predefined threshold \(\tau\) and the reverse model assigns the token a better rank than the forward model:
    
    \vspace{-2pt}
    \begin{equation}
    \scalebox{0.95}{$
    \mathcal{C}_i
    =
    \left[d_i\geq\tau\right]
    \land
    \left[r_i^F\geq r_i^R\right]
    $}.
    \label{eq:probability_fusion_condition}
    \end{equation}
    
    When the fusion condition is satisfied, the forward and reverse probabilities are combined by simple averaging; alternative fusion patterns are provided in the Appendix \ref{appendix:alternative-probability-fusion}. Otherwise, the original forward probability is retained. The resulting fused probability is given by:
    
    \vspace{-10pt}
    \begin{equation}
    \scalebox{0.95}{$
    \tilde{p}_i
    =
    \begin{cases}
    \dfrac{1}{2}
    \left[
    p_F(t_i)+p_R(t_i)
    \right],
    &
    \mathcal{C}_i=1,
    \\[6pt]
    p_F(t_i),
    &
    \mathcal{C}_i=0.
    \end{cases}
    $}
    \label{eq:probability_fusion}
    \end{equation}
    
    In this way, the fusion retains the forward probability when it is reliable on its own direction, and otherwise supplements it with information from the reverse direction.

    \subsection{LogRank Reweighting}
    
    In addition to probability fusion, APP-DetectLLM uses the agreement between forward and reverse LogRank positions to determine the contribution of each token. Tokens with stronger bidirectional agreement receive larger weights, while tokens with substantial directional discrepancy retain the original weight.
    
    Based on the LogRank discrepancy $d_i$ defined in Eq.~\ref{eq:logrank_discrepancy}, the token weight is formulated as
    \vspace{-2pt}
    \begin{equation}
    \scalebox{0.95}{$
    w_i
    =
    \begin{cases}
    1+\lambda\exp(-k d_i),
    &
    d_i<\tau,
    \\[4pt]
    1,
    &
    d_i\geq\tau,
    \end{cases}
    $}
    \label{eq:logrank_reweighting}
    \end{equation}

    \noindent where $\lambda$ controls the maximum additional token
    weight and $k$ determines the decay rate. Tokens with
    closer bidirectional rankings receive larger weights,
    which gradually decay as the discrepancy increases.
    Once $d_i$ reaches $\tau$, the token retains its original
    weight of 1. Sharing the threshold $\tau$ with probability
    fusion ensures that tokens undergoing probability correction
    are not simultaneously assigned additional weights,
    allowing the two mechanisms to operate in complementary
    regimes.

    \subsection{APP Score Computation}
    
    APP-DetectLLM computes PPL using the fused token
    probabilities and applies shared token weights to
    both PPL and XPPL:
    \vspace{-0.05pt}
    \begin{equation}
    \begin{gathered}
    \scalebox{0.88}{$
    \log \operatorname{PPL}_{\mathrm{APP}}(s)
    =
    -\frac{1}{L-1}
    \sum_{i=2}^{L}
    w_i\log \tilde{p}_i
    $},
    \\
    \scalebox{0.88}{$
    \log \operatorname{XPPL}_{\mathrm{APP}}(s)
    =
    -\frac{1}{L-1}
    \sum\limits_{i=2}^{L}
    w_i
    \sum\limits_{v\in\mathcal{V}}
    p_M(v)
    \log p_{\hat{M}}(v)
    $}.
    \label{eq:app_ppl & xppl}
    \end{gathered}
    \end{equation}
    
    According to prior work \cite{hans2024spotting}, the ratio of log-perplexity to cross-perplexity offers a highly effective signal for distinguishing LLM-generated text. Based on this observation, we define the APP score in the log domain as the ratio between the log-PPL\textsubscript{APP} and log-XPPL\textsubscript{APP}:
    \begin{equation}
    \scalebox{1.1}{$
    S_{\mathrm{APP}}(s)
    =
    \frac{\log \operatorname{PPL}_{\mathrm{APP}}(s)}{\log \operatorname{XPPL}_{\mathrm{APP}}(s)}
    $}.
    \label{eq:app_score}
    \end{equation}
    
    Finally, given a predefined detection threshold $\gamma$, the input text is classified according to
    \vspace{-10pt}

    \begin{equation}
    \scalebox{0.95}{$
    \operatorname{Decision}(s)
    =
    \begin{cases}
    \mathrm{Human\text{-}written},
    &
    S_{\mathrm{APP}}(s)>\gamma,
    \\[4pt]
    \mathrm{LLM\text{-}generated},
    &
    S_{\mathrm{APP}}(s)\leq\gamma.
    \end{cases}
    $}
    \label{eq:app_detection}
    \end{equation}

    \section{Experiments}

\subsection{Experimental Setup}

\paragraph{Datasets.} We conduct evaluations on two diverse and high-quality public benchmarks: HART \cite{bao2025decoupling} and DetectRL \cite{wu2024detectrl} to ensure a fair and comprehensive comparison across real-world scenarios.

\paragraph{Baselines.} We compare APP with classic zero-shot detectors including Likelihood \cite{hashimoto2019unifying}, LogRank \cite{gehrmann2019gltr}, Entropy \cite{ippolito2020automatic} and LRR \cite{su2023detectllm}, as well as recent strong methods such as Fast-DetectGPT \cite{bao2023fast}, Binoculars \cite{hans2024spotting}, IRM \cite{liuzero}, and NTS \cite{ma2026zero}.

\paragraph{Metrics.} We report AUROC \cite{jimenez2012insights} and F1 score to evaluate the detection performance of zero-shot detectors.

\paragraph{Surrogate models.} Research \cite{bao2025glimpse} has shown that different LLMs used in experiments can introduce significant performance variation. To eliminate this factor, we standardize surrogate models across all detectors. For forward models, we adopt Falcon \cite{almazrouei2023falcon} model series (Falcon-7B \& Falcon-7B-Instruct) following existing works \cite{hans2024spotting}. For the reverse model, we use LEDOM \cite{yin2026ledom}.

\paragraph{Implementation details.} We conduct our experiments on NVIDIA A100 GPUs (80~GB each). We set the discrepancy threshold $\tau = 0.1$, maximum additional weight $\lambda=10$ and the decay coefficient $k=10$ by default. More details are shown in Appendix \ref{appendix: Supplymentary Implementation Details}.

\begin{table*}[t]
    \centering
    \captionsetup{skip=5pt}
    \small
    \setlength{\tabcolsep}{5pt}
    \begin{tabular*}{\textwidth}{@{\extracolsep{\fill}}lccccccccccc@{}}
        \toprule
        \multirow{2}{*}{\textbf{Detector}} & \multicolumn{6}{>{\columncolor{blue!12}}c}{\textbf{HART}} & \multicolumn{5}{>{\columncolor{orange!18}}c}{\textbf{DetectRL}} \\
        & ArXiv & Essay & News & Writ. & \textbf{All} & \textbf{F1} & GPT & Claude & PaLM & \textbf{All} & \textbf{F1} \\ \midrule
        Likelihood & 51.22 & 62.34 & 44.59 & 59.76 & 54.55 & 66.67 & 65.82 & 46.94 & 59.69 & 58.06 & 66.71 \\
        LogRank & 52.23 & 60.40 & 45.79 & 58.23 & 54.20 & 66.67 & 65.03 & 47.44 & 59.45 & 57.77 & 66.72 \\
        Entropy & 50.55 & 64.64 & 42.19 & 67.85 & 56.76 & 66.70 & 63.97 & 61.47 & 72.52 & 66.36 & 66.71 \\
        LRR & 55.53 & 53.24 & 51.72 & 53.67 & 53.50 & 66.67 & 60.89 & 49.08 & 57.01 & 55.62 & 66.72 \\
        Fast-DetectGPT & 74.52 & 71.86 & 73.32 & 76.04 & 73.84 & 68.31 & 84.34 & 56.41 & 73.71 & 71.32 & 67.57 \\
        Binoculars & 74.66 & 72.22 & 73.48 & 76.42 & 74.04 & 68.81 & 85.18 & 57.19 & 76.24 & 72.76 & 67.35 \\
        IRM & 84.71 & 73.59 & 81.31 & 78.12 & 79.00 & 73.52 & 88.51 & 72.27 & 75.55 & 78.30 & 72.25 \\
        NTS & 78.18 & 71.05 & 74.88 & 77.08 & 75.26 & 68.96 & 78.99 & 58.47 & 68.35 & 68.70 & 66.78 \\ \midrule
        \textbf{APP-DetectLLM} & \textbf{86.25} & \textbf{78.94} & \textbf{81.35} & \textbf{80.10} & \textbf{81.61} & \textbf{75.38} & \textbf{90.68} & \textbf{73.84} & \textbf{83.70} & \textbf{82.75} & \textbf{75.95} \\
        \bottomrule
    \end{tabular*}
    \caption{Detection performance on HART and DetectRL (AUROC and F1, \%).}
    \label{table:main-results}
\end{table*}

\subsection{Main Results}

\begin{figure*}[t]
    \centering
    \captionsetup{skip=5pt}
    \includegraphics[width=\linewidth,trim=0 8bp 0 0,clip]{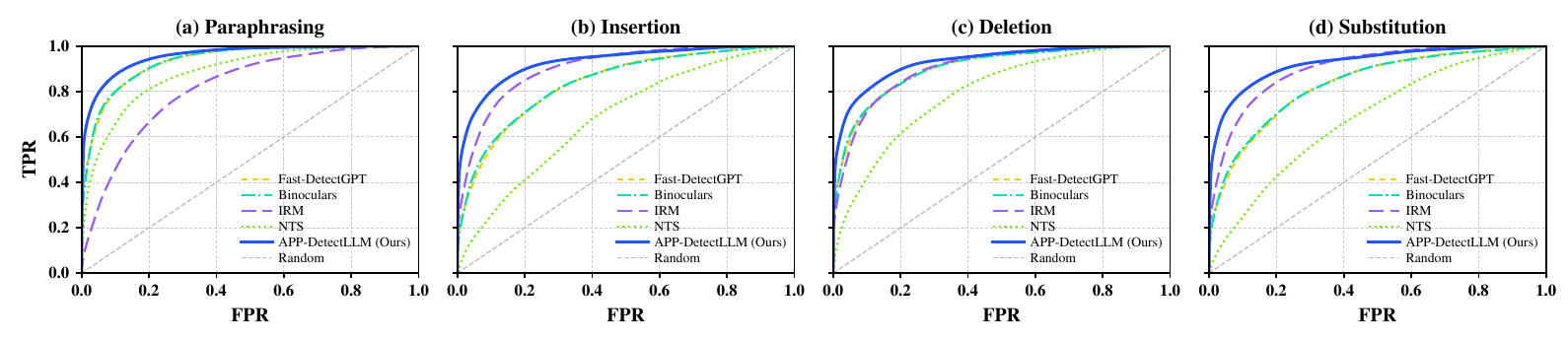}

    \caption{ROC curves under four text attacks.}
    \label{fig:attack_results}
\end{figure*}

\begin{figure}[t]
    \centering
    \captionsetup{skip=5pt}
    \includegraphics[width=\linewidth,trim=0 10bp 0 0,clip]{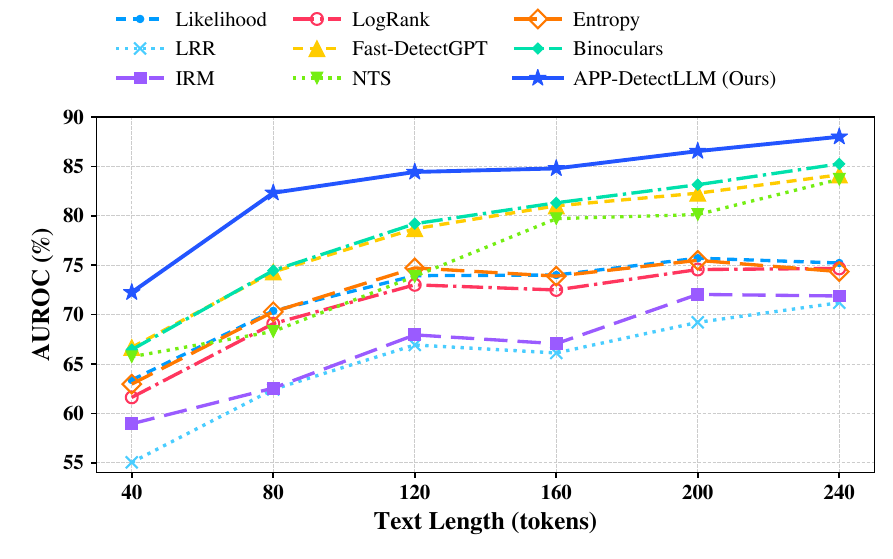}

    \caption{AUROC across input lengths.}
    \label{figure:vary_lengths}
\end{figure}

We evaluate APP-DetectLLM against eight zero-shot baselines on HART and DetectRL, which cover diverse text domains and source models. To evaluate performance across these diverse settings, we report AUROC to assess discrimination across thresholds and F1 to summarize precision and recall. For each benchmark, we pool all domains (HART) or source models (DetectRL) into a single test set. The ``All'' column reports pooled AUROC, and the F1 column reports the maximum F1 over thresholds on the same test set.

As shown in Table~\ref{table:main-results}, APP-DetectLLM outperforms all baselines on both benchmarks, achieving pooled AUROC scores of 81.61\% on HART and 82.75\% on DetectRL, with corresponding F1 scores of 75.38\% and 75.95\%. Compared with IRM, the strongest baseline on both benchmarks, APP-DetectLLM improves pooled AUROC by 2.61 and 4.45 percentage points, respectively. These consistent gains support the motivation behind APP-DetectLLM. Prefix-conditioned probabilities alone may provide an incomplete account of how predictable a token is in its full context. Incorporating complementary evidence from subsequent tokens can therefore yield more informative token probability estimates for detection.

\subsection{Robustness}

\subsubsection{Robustness against Various Attacks}
\label{Robustness against Various Attacks}

Figure~\ref{fig:attack_results} presents ROC curves for APP-DetectLLM and the baselines under four attacks. We consider two types of attacks that modify the text at different scales. We use DIPPER \cite{krishna2023paraphrasing} for paraphrasing and apply random insertion, deletion, and substitution for token-level editing. Appendix~\ref{appendix:additional experimental results} provides detailed numerical results. 

APP-DetectLLM consistently achieves high true positive rates at low false positive rates (FPRs) and the highest AUROC across all four attacks. The advantage of bidirectional information is more pronounced under insertion, deletion, and substitution, where local edits can substantially alter the original token probability distribution. Under paraphrasing, APP-DetectLLM also maintains strong detection performance despite substantial lexical and structural changes to the generated text. Together, these results indicate robustness to both local token-level perturbations and global paraphrasing.

\begin{table*}[t]
    \centering
    \captionsetup{skip=5pt}
    \small
    \setlength{\tabcolsep}{4pt}
    \begin{tabular*}{\textwidth}{@{\extracolsep{\fill}}lccccccc@{}}
        \toprule
        & \multicolumn{4}{c}{\cellcolor[HTML]{DCDEFC}\textbf{HART}} & \multicolumn{3}{c}{\cellcolor[HTML]{FFE3E1}\textbf{DetectRL}} \\
        \multirow{-2}{*}{\textbf{Detector}} & ArXiv & Essay & News & Writing & GPT & Claude & PaLM \\
        \midrule
        Binoculars & 74.66 & 72.22 & 73.48 & 76.42 & 85.18 & 57.19 & 76.24 \\
        APP + Mistral-7B-Instruct-v0.1 & 75.62 & 70.52 & 72.67 & 74.87 & 85.04 & 60.97 & 72.02 \\
        APP + Qwen2.5-7B-Instruct & 76.28 & 71.20 & 73.01 & 74.77 & 85.43 & 59.99 & 75.92 \\
        APP + Llama-3.1-8B-Instruct & 74.40 & 71.47 & 71.27 & 74.60 & 82.91 & 59.20 & 76.36 \\
        APP + LEDOM & \textbf{86.25} & \textbf{78.94} & \textbf{81.35} & \textbf{80.10} & \textbf{90.68} & \textbf{73.84} & \textbf{83.70} \\
        \bottomrule
    \end{tabular*}
    \caption{AUROC (\%) for Binoculars and APP-DetectLLM with different third models.}
    \label{tab:app-third-model}
\end{table*}

\subsubsection{Robustness on Different Lengths}

Previous studies suggest that the amount of available context can substantially affect the reliability of detectors, particularly for short texts \cite{bao2025decoupling}. To investigate this effect, we evaluate all zero-shot detectors at six input lengths ranging from 40 to 240 tokens.

As shown in Figure~\ref{figure:vary_lengths}, APP-DetectLLM outperforms all eight baselines at every input length. Averaged across lengths, its AUROC exceeds those of Binoculars and Fast-DetectGPT by 4.8 and 5.2 percentage points, respectively. The advantage is most pronounced for short texts. APP-DetectLLM already achieves a substantially higher AUROC at~40~tokens and reaches its largest margin over the strongest baseline at~80~tokens. One possible explanation is that forward-only models have access to relatively little preceding context in short texts, especially for early tokens. APP-DetectLLM can also exploit complementary information from subsequent tokens, providing richer and more informative token-level probability signals for detection.

\begin{table}[t]
    \small
    \centering
    \captionsetup{skip=5pt}
    \setlength{\tabcolsep}{3pt}
    \begin{tabular*}{\linewidth}{@{\extracolsep{\fill}}lcccc@{}}
        \toprule
        \textbf{Subset}
        & \textbf{APP-D.}
        & \textbf{w/o Fusion}
        & \textbf{w/o Rew.}
        & \textbf{w/o Both} \\
        \midrule
        \multicolumn{5}{>{\columncolor{blue!12}}l}{\textit{HART}} \\
        ArXiv & \textbf{86.25} & 85.42 & 78.95 & 74.66 \\
        Essay & \textbf{78.94} & 78.08 & 75.97 & 72.22 \\
        News & 81.35 & \textbf{81.73} & 75.28 & 73.48 \\
        Writ. & \textbf{80.10} & 79.10 & 78.13 & 76.42 \\
        \midrule
        \multicolumn{5}{>{\columncolor{orange!18}}l}{\textit{DetectRL}} \\
        GPT & 90.68 & \textbf{92.52} & 86.48 & 85.18 \\
        Claude & \textbf{73.84} & 71.80 & 71.54 & 57.19 \\
        PaLM & \textbf{83.70} & 80.46 & 83.61 & 76.24 \\
        \bottomrule
    \end{tabular*}

    \caption{AUROC (\%) for APP-DetectLLM (APP-D.) and its ablations. Rew. denotes reweighting.}
    \label{tab:ablation}
\end{table}

\subsection{Ablation Studies}

\subsubsection{Impact of Reverse Direction}
\label{sec:app-direction-controls}

To investigate whether the performance gains of APP-DetectLLM
arise from reverse-context information or simply from introducing
an additional language model, we keep the two forward models in
Binoculars fixed and replace LEDOM with each of three comparably
sized forward models.

As shown in Table~\ref{tab:app-third-model}, each replacement improves AUROC over Binoculars on some subsets but lowers it on others. In contrast, the variant with LEDOM achieves the highest AUROC across all seven subsets. This suggests that additional forward models, despite their architectural differences, remain limited to preceding context. Reverse predictions provide complementary information from subsequent context, contributing to more consistent improvements across domains and source models.

\begin{figure}[t]
    \centering
    \captionsetup{skip=5pt}
    \includegraphics[width=\linewidth,trim=0 8bp 0 0,clip]{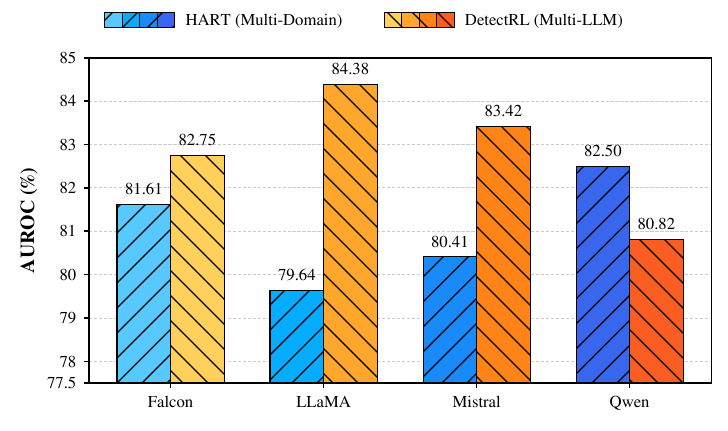}

    \caption{AUROC by forward model pair.}
    \label{fig:surrogate_graph}
\end{figure}

\begin{figure*}[t]
    \centering
    \captionsetup{skip=5pt}
    \includegraphics[width=\linewidth,trim=0 9bp 0 0,clip]{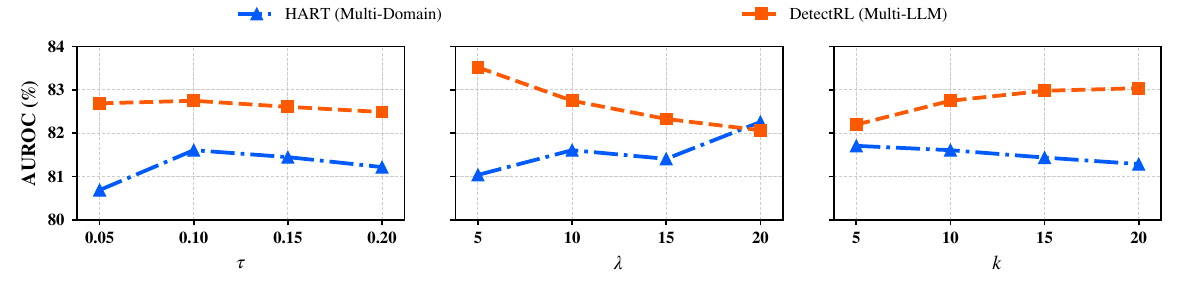}

    \caption{AUROC across hyperparameter settings.}
    \label{fig:parameter_sensitivity}
\end{figure*}

\begin{figure}[t]
    \centering
    \captionsetup{skip=5pt}
    \includegraphics[width=\linewidth,trim=0 13bp 0 0,clip]{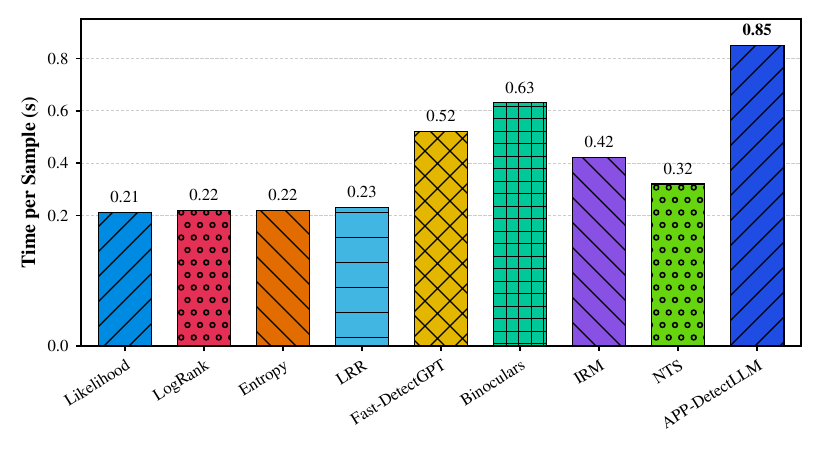}

    \caption{Mean processing time per sample.}
    \label{fig:time cost}
\end{figure}

\subsubsection{Impact of Modules}
\label{Impact of Modules.}

Table~\ref{tab:ablation} examines the contributions of probability fusion and LogRank reweighting. The \textit{w/o Fusion} variant retains the original forward probabilities, while \textit{w/o Rew.} assigns equal weight to all tokens. The \textit{w/o Both} variant removes both modules simultaneously. Overall, both modules contribute to detection performance, with Reweighting exhibiting a more pronounced effect across most subsets. This disparity may be attributed to the inherent relationship between PPL and XPPL underlying the detection criterion. Although Fusion incorporates complementary contextual information into token probability estimation, its asymmetric modification of PPL may partially disrupt the correspondence between PPL and XPPL, thereby limiting its effectiveness. In contrast, Reweighting applies identical token weights to both metrics, maintaining consistency in their aggregation. Removing Reweighting results in an average AUROC decrease of 3.56 percentage points, while removing both modules leads to a substantially larger decrease of 8.50 percentage points. The most pronounced decline occurs on Claude, where AUROC drops from 73.84\% to 57.19\%, highlighting the complementary contributions of both modules.

\subsubsection{Impact of Surrogate Models}

Figure~\ref{fig:surrogate_graph} compares four forward model pairs. We evaluate Falcon-7B with Falcon-7B-Instruct, Llama-7B with Llama-2-7B, Mistral-v0.1-7B with Mistral-v0.1-7B-Instruct, and Qwen2.5-7B with Qwen2.5-7B-Instruct. The Llama pair achieves the highest Multi-LLM AUROC (84.38\%) and the largest gain over its Multi-Domain result (4.74 percentage points). Mistral and Falcon also perform better in the Multi-LLM setting, while Qwen is the only pair to show the opposite trend, achieving 82.50\% on Multi-Domain and 80.82\% on Multi-LLM. Across all four pairs, mean AUROC is slightly higher on Multi-LLM (82.84\%) than on Multi-Domain (81.04\%). These results suggest that APP-DetectLLM maintains consistent detection performance across different backbones without relying on any single model pair. The most suitable choice of surrogate models may therefore depend on the intended deployment scenario.

\subsection{Hyperparameter Sensitivity}

Figure~\ref{fig:parameter_sensitivity} shows how AUROC on HART and DetectRL varies with the discrepancy threshold $\tau$, maximum additional weight $\lambda$, and decay coefficient~$k$.

APP-DetectLLM exhibits low sensitivity to individual
hyperparameter variations, with AUROC fluctuations
within 2 percentage points on both benchmarks. Performance peaks at $\tau=0.10$ and declines slightly at either extreme. Lower thresholds make more tokens eligible for fusion but restrict reweighting, while higher thresholds favor reweighting and limit fusion. The best $\lambda$ differs between Multi-LLM ($5$) and Multi-Domain ($20$), suggesting that the preferred reweighting strength depends on the data distribution. Increasing $k$ from 5 to 20 changes AUROC by less than 0.9 percentage points, with a slight gain on Multi-LLM and little change on Multi-Domain.

\subsection{Efficiency Analysis}

Detection efficiency is critical in practical applications, where slow inference can limit large-scale or real-time monitoring. Figure~\ref{fig:time cost} reports the mean processing time per sample for APP-DetectLLM and all baseline detectors. Likelihood, LogRank, Entropy, and LRR are the fastest (0.21--0.23~s), as they compute simple statistics without additional model inference. NTS and IRM take 0.32~s and 0.42~s, respectively, followed by Fast-DetectGPT (0.52~s) and Binoculars (0.63~s). APP-DetectLLM requires the most time (0.85~s per sample) but also achieves the strongest detection performance. These results illustrate a trade-off between detection performance and inference speed. In practice, the choice of detector depends on the relative importance of these two requirements.

\section{Conclusion}

    In this paper, we introduce APP-DetectLLM, a zero-shot detection method based on Anti-Parallel Probability (APP) for identifying LLM-generated text. To address the limitations of prefix-conditioned probability estimation, APP-DetectLLM selectively integrates suffix-conditioned probabilities through conditional probability fusion and adjusts token contributions according to bidirectional ranking consistency via LogRank reweighting. Extensive experiments on HART and DetectRL demonstrate its superior detection performance and robustness across various attacks and input lengths. Our findings highlight the value of subsequent context as a complementary source of information for zero-shot LLM-generated text detection.

\section*{Limitations}

    APP-DetectLLM employs predefined thresholds and
    bidirectional ranking consistency to determine token
    contributions. Future research could further examine
    the relationship between bidirectional rank agreement
    and token-level discriminative value, as well as
    quantify the impact of token alignment discrepancies
    on detection performance. Exploring adaptive fusion
    criteria and continuous weighting mechanisms may
    also facilitate more effective utilization of
    bidirectional contextual information.

\appendix

\clearpage

\section{Supplementary Implementation Details}
\label{appendix: Supplymentary Implementation Details}
    We use Falcon-7B as the observer model and Falcon-7B-Instruct as the forward model. For reverse probability estimation, we use LEDOM-7B. All three models are loaded in BF16 precision and kept in evaluation mode during inference. The forward tokenizer is initialized from Falcon-7B-Instruct, while the reverse tokenizer is initialized from the corresponding reverse model. If a tokenizer does not provide a padding token, its EOS token is used as the padding token. The maximum token length is set to 1024.

\section{Dataset and Baseline Details}
\label{appendix: Dataset and Baseline Details}
    %Dataset 具体信息 数据划分 / 数据规模 Baseline 配置 各 baseline 的模型与参数
    \paragraph{Evaluation data and sampling.}
    For the main experiments, we use the ArXiv, Essay, News, and Writing subsets of HART and the GPT, Claude, and PaLM subsets of DetectRL. For each subset, we take the first 1,000 human-written texts and the first 1,000 model-generated texts in the original file order, yielding 2,000 examples per subset. We label human-written texts as negative and model-generated texts as positive. Using the fixed file order removes variation due to random subsampling. For the text-length experiments, we use 900 samples at each predefined token length.
    
    \paragraph{Robustness evaluation.}
    We construct 2,000 samples for each setting. For the token-level attacks, we edit both human-written
    and LLM-generated texts. We generate the latter using
    \texttt{gpt-4o-2024-11-20} with a temperature of 1.0
    and a top-$p$ value of 1.0. The token-level perturbation
    rate is set to 1\% of the original token count. For paraphrasing attacks, we employ DIPPER
    \cite{krishna2023paraphrasing} with both lexical and order
    diversity set to 60 and all other generation parameters
    left at their default values.
    
    \paragraph{Baseline configurations.}
    We use Falcon-7B-Instruct as the surrogate model for Likelihood, LogRank, Entropy, LRR, and NTS. For Fast-DetectGPT, Binoculars, and IRM, we use Falcon-7B-Instruct to compute token probabilities and Falcon-7B to model the reference distribution. The remaining parameters and implementation settings follow the original code for each baseline.

    \paragraph{Detection metrics.}
    We compute AUROC from continuous detection scores. For APP-DetectLLM and each baseline, we sweep the decision threshold on the pooled \texttt{All} test set separately for HART and DetectRL. We report the maximum F1 attained on each pooled test set, using the same examples for threshold selection and F1 computation.

\begin{table*}[t]
    \centering
    \begin{tabular*}{\textwidth}{@{\extracolsep{\fill}}lccccccc@{}}
    \toprule
     & \multicolumn{4}{c}{\cellcolor[HTML]{DCDEFC}\textbf{HART}} & \multicolumn{3}{c}{\cellcolor[HTML]{FFE3E1}\textbf{DetectRL}} \\
    \multirow{-2}{*}{\textbf{Statistic}} & ArXiv & Essay & News & Writ. & GPT & Claude & PaLM \\ 
    \midrule 
    Texts & 2000 & 2000 & 2000 & 2000 & 2000 & 2000 & 2000 \\
    Falcon spans & 370100 & 374634 & 375260 & 432379 & 419131 & 411404 & 411404 \\
    Exact matches & 327047 & 348909 & 328899 & 387923 & 379888 & 373100 & 373100 \\
    Exact match rate & 88.36 & 93.13 & 87.64 & 89.71 & 90.63 & 90.68 & 90.68 \\
    \bottomrule
    \end{tabular*}
    \caption{Exact character-span matches after alignment. The final row reports the exact-match rate (\%) relative to Falcon spans.}
    \label{tab:app-exact-span}
\end{table*}

\begin{table*}[t]
    \centering
    \begin{tabular*}{\textwidth}{@{\extracolsep{\fill}}lccccccc@{}}
    \toprule
    & \multicolumn{4}{c}{\cellcolor[HTML]{DCDEFC}\textbf{HART}}
    & \multicolumn{3}{c}{\cellcolor[HTML]{FFE3E1}\textbf{DetectRL}} \\
    \multirow{-2}{*}{\textbf{Correction Strategy}}
    & ArXiv & Essay & News & Writ. & GPT & Claude & PaLM \\
    \midrule
    Complete Replacement
    & \textbf{81.98} & 67.85 & \textbf{81.27} & \textbf{82.33}
    & 80.06 & 64.85 & 57.11 \\
    Direct Addition
    & 79.14 & 75.55 & 75.21 & 77.80
    & 81.70 & 70.11 & 81.78 \\
    Parameterized Fusion
    & 73.67 & 71.71 & 67.04 & 69.47
    & 86.27 & 71.52 & 83.52 \\
    Document-level Average
    & 74.53 & 72.28 & 77.77 & 76.38
    & 82.26 & 53.67 & 80.80 \\
    Unconditional Fusion
    & 71.42 & 72.23 & 71.94 & 76.62
    & 81.24 & 48.41 & 70.83 \\
    Average Fusion (used)
    & 78.95 & \textbf{75.97} & 75.28 & 78.13
    & \textbf{86.48} & \textbf{71.54} & \textbf{83.61} \\
    \bottomrule
    \end{tabular*}
    \caption{Results of different correction strategies on HART \& DetectRL.}
    \label{tab:alternative_probability}
\end{table*}

\section{Anti-Parallel Token Alignment}

     We provide details on how the alignment is performed and how the aligned tokens are subsequently used. The alignment process is based on the maximum character-span overlap between the forward and reverse tokenizations of the input text. Specifically, the forward tokenizer first produces the token sequence $\{t_i^F\}_{i=1}^{L}$, which serves as the primary reference sequence throughout the subsequent computation. For each forward token $t_i^F$, we identify the reverse token $t_j^R$ with the maximum overlap in their character spans and establish them as an aligned token pair.

    All subsequent token-level calculations and weighting operations are performed with respect to the forward token sequence $\{t_i^F\}_{i=1}^{L}$ and its corresponding reverse tokens $\{t_j^R\}_{j=1}^{\hat{L}}$. Thus, the reverse token sequence only provides the corresponding reverse probability and ranking information for each forward token, while the final token-level scores remain indexed by the forward sequence.

    Consider a hypothetical tokenization of \textbf{unhappy}. The forward tokenizer produces \textbf{un} over $[0,2)$ and \textbf{happy} over $[2,7)$, while a reverse token maps to the whole word over $[0,7)$. Equation~(6) aligns \textbf{happy} with the reverse token covering \textbf{unhappy}, with five characters in common. The two probabilities and ranks refer to their respective tokens, so their average probability and LogRank discrepancy are approximate features derived from overlapping spans. To quantify how often the alignment pairs cover the same text, we count a match as exact when both spans have identical character boundaries. Table~\ref{tab:app-exact-span} reports exact match rates.
    
    This design also clarifies the relationship between token alignment and the underlying Binoculars framework. Token alignment itself does not introduce an additional detection signal. Instead, it establishes the correspondence required to incorporate reverse-model information into the forward-token-based computation. When both probability fusion and LogRank reweighting are removed, the remaining computation uses the aligned forward token probabilities without any additional modification. Therefore, the resulting APP-DetectLLM variant is equivalent to the original Binoculars computation, which explains why the corresponding ``w/o Both'' setting produces the same detection results as Binoculars in Table \ref{tab:ablation}.

\section{Alternative Probability Correction}
\label{appendix:alternative-probability-fusion}

    We compare average fusion with five alternative
    strategies for incorporating reverse contextual
    information. To isolate their contributions, we
    disable LogRank reweighting across all configurations
    while retaining the same forward-based XPPL
    computation. Table~\ref{tab:alternative_probability}
    summarizes the results.
    
   \paragraph{Complete Replacement.}
    When the forward probability inadequately captures
    the full context of a token, a straightforward
    strategy is to replace it with the corresponding
    reverse probability. For tokens satisfying the
    correction condition $\mathcal{C}_i=1$, we define:
    \begin{equation}
    \scalebox{0.95}{$
    \tilde{p}_i
    =
    \begin{cases}
    p_R(t_i),
    &
    \mathcal{C}_i=1,
    \\[6pt]
    p_F(t_i),
    &
    \mathcal{C}_i=0.
    \end{cases}
    $}
    \label{eq:probability_replacement}
    \end{equation}

    Although effective on several HART subsets,
    complete replacement exhibits inconsistent
    performance across datasets. Since XPPL is
    computed entirely from forward probabilities,
    discarding forward information in PPL may
    disrupt the correspondence between these
    two metrics.

    \paragraph{Direct Addition.}
    To preserve the original forward probability,
    we directly add the corresponding reverse
    probability whenever the correction condition
    is satisfied:
    \begin{equation}
    \scalebox{0.95}{$
    \tilde{p}_i
    =
    \begin{cases}
    p_F(t_i)+p_R(t_i),
    &
    \mathcal{C}_i=1,
    \\[6pt]
    p_F(t_i),
    &
    \mathcal{C}_i=0.
    \end{cases}
    $}
    \label{eq:probability_addition}
    \end{equation}

    This strategy incorporates complementary
    information from the reverse model while
    preserving the original forward probability.
    However, the forward probability retains
    its original coefficient, limiting the ability
    of this strategy to attenuate potentially
    unreliable forward predictions.

    \begin{table*}[t]
    \centering
    \begin{tabular*}{\textwidth}{@{\extracolsep{\fill}}lcccc@{}}
    \toprule
    \textbf{Detectors} & \textbf{Paraphrase} & \textbf{Insertion} & \textbf{Deletion} & \textbf{Substitution} \\ \midrule
    \rowcolor{gray!20}
    \multicolumn{5}{c}{\textbf{SOTA Zero-Shot Detectors}} \\
    Fast-DetectGPT & 93.82 & 83.98 & 90.50 & 83.43 \\
    Binoculars & 93.86 & 84.13 & 90.49 & 83.59 \\
    IRM & 81.82 & 90.60 & 90.45 & 90.32 \\
    NTS & 88.67 & 68.63 & 79.59 & 68.49 \\
    APP-DetectLLM & \textbf{95.92} & \textbf{93.07} & \textbf{93.31} & \textbf{92.73} \\ 
    \bottomrule
    \end{tabular*}
    \caption{Results of robustness against various attacks.}
    \end{table*}

    \begin{table*}[t]
    \centering
    \begin{tabular*}{\textwidth}{@{\extracolsep{\fill}}lcccccc@{}}
    \toprule
    Detectors & 40 & 80 & 120 & 160 & 200 & 240 \\ 
    \midrule
    Likelihood & 63.38 & 70.38 & 73.95 & 74.01 & 75.72 & 75.23 \\
    LogRank & 61.62 & 69.09 & 73.02 & 72.50 & 74.57 & 74.68 \\
    Entropy & 62.97 & 70.29 & 74.73 & 73.90 & 75.5 & 74.36 \\
    LRR & 55.04 & 62.43 & 66.93 & 66.12 & 69.22 & 71.21 \\
    Fast-DetectGPT & 66.68 & 74.33 & 78.70 & 81.02 & 82.30 & 84.16 \\
    Binoculars & 66.45 & 74.47 & 79.21 & 81.33 & 83.16 & 85.27 \\
    IRM & 58.95 & 62.56 & 67.95 & 67.06 & 72.05 & 71.89 \\
    NTS & 65.74 & 68.30 & 73.88 & 79.72 & 80.14 & 83.71 \\
    APP-DetectLLM & \textbf{72.26} & \textbf{82.34} & \textbf{84.45} & \textbf{84.81} & \textbf{86.56} & \textbf{88.02} \\ 
    \bottomrule
    \end{tabular*}
    \caption{Results of robustness on different lengths.}
    \end{table*}

\begin{table}[t]
    \centering
    \small
    \setlength{\tabcolsep}{6pt}
    \begin{tabular*}{\columnwidth}{@{\extracolsep{\fill}}cccc@{}}
        \toprule
        Parameter & Value & Multi-Domain & Multi-LLM \\
        \midrule
        \multirow{4}{*}{$\tau$}
        & 0.05 & 80.69 & 82.69 \\
        & 0.10 & 81.61 & 82.75 \\
        & 0.15 & 81.45 & 82.61 \\
        & 0.20 & 81.22 & 82.49 \\
        \midrule
        \multirow{4}{*}{$\lambda$}
        & 5  & 81.04 & 83.52 \\
        & 10 & 81.61 & 82.75 \\
        & 15 & 81.41 & 82.33 \\
        & 20 & 82.26 & 82.07 \\
        \midrule
        \multirow{4}{*}{$k$}
        & 5  & 81.71 & 82.20 \\
        & 10 & 81.61 & 82.75 \\
        & 15 & 81.44 & 82.98 \\
        & 20 & 81.29 & 83.04 \\
        \bottomrule
    \end{tabular*}
    \caption{Detailed AUROC results for parameter sensitivity analysis.}
    \label{tab:parameter_sensitivity}
\end{table}

   \paragraph{Parameterized Fusion.}
    We further introduce a parameterized strategy
    that dynamically adjusts the contributions of
    forward and reverse probabilities according to
    their LogRank discrepancy $d_i$:
    \begin{equation}
    \scalebox{0.95}{$
    \tilde{p}_i
    =
    \begin{cases}
    e^{-kd_i}p_F(t_i)
    +
    \left(1-e^{-kd_i}\right)p_R(t_i),
    &
    \mathcal{C}_i=1,
    \\[6pt]
    p_F(t_i),
    &
    \mathcal{C}_i=0.
    \end{cases}
    $}
    \label{eq:probability_parameterized}
    \end{equation}
    where $k$ controls the decay rate of the forward
    probability weight. As $d_i$ increases, greater
    weight is assigned to the reverse probability.
    Although this design adaptively reduces the
    influence of potentially unreliable forward
    predictions, its performance is sensitive to
    $k$ and varies across datasets.

    \paragraph{Document-level Average.}
    We independently compute forward and reverse
    document-level scores using their respective
    log-PPL values and a shared forward-based
    log-XPPL, and then average the two scores.
    This strategy incorporates bidirectional
    information without explicitly accounting
    for token-level discrepancies.

    \paragraph{Unconditional Fusion.}
    We directly average the forward and reverse
    probabilities of all valid aligned tokens,
    irrespective of the correction condition.
    This strategy may introduce unnecessary
    modifications to reliable forward predictions,
    thereby weakening their discriminative value.

    \paragraph{Average Fusion.}
    Finally, we adopt conditional average fusion
    as the probability correction strategy in
    APP-DetectLLM:
    \begin{equation}
    \scalebox{0.95}{$
    \tilde{p}_i
    =
    \begin{cases}
    \dfrac{1}{2}
    \left[
    p_F(t_i)+p_R(t_i)
    \right],
    &
    \mathcal{C}_i=1,
    \\[6pt]
    p_F(t_i),
    &
    \mathcal{C}_i=0.
    \end{cases}
    $}
    \label{eq:average_fusion}
    \end{equation}

    Average fusion outperforms document-level
    averaging on six of seven subsets and
    unconditional fusion on all seven subsets.
    These results highlight the importance of
    selectively incorporating reverse contextual
    information at the token level. By preserving
    reliable forward predictions and correcting
    potentially inaccurate ones, average fusion
    achieves a favorable balance between both
    directions without introducing additional
    fusion parameters.

\section{Additional Experimental Results}
\label{appendix:additional experimental results}

    In this section, we provide the numerical results corresponding to the experiments presented as figures in the main paper. These detailed results supplement the visualized comparisons and facilitate a more precise examination of the performance differences among different methods and experimental settings.

\twocolumn[{
\begin{minipage}{\textwidth}
\centering
\captionsetup{type=table,skip=5pt}
\small
\setlength{\tabcolsep}{4pt}
\renewcommand{\arraystretch}{0.99}
\begin{tabular*}{\linewidth}{@{\extracolsep{\fill}}lccccccc@{}}
\toprule
\multirow{2}{*}{\textbf{Configuration}}
 & \multicolumn{4}{c}{\cellcolor[HTML]{DCDEFC}\textbf{HART}}
 & \multicolumn{3}{c}{\cellcolor[HTML]{FFE3E1}\textbf{DetectRL}} \\
 & ArXiv & Essay & News & Writing & GPT & Claude & PaLM \\
\midrule
\multicolumn{8}{c}{\cellcolor[HTML]{E6E6E6}\textbf{Likelihood}} \\
Forward & 51.22 & 62.34 & 44.59 & 59.76 & 65.82 & 46.94 & 59.69 \\
LEDOM & 45.95 & 61.36 & \textbf{47.78} & 57.23 & 60.08 & 42.14 & 64.49 \\
Reweighting Only & \textbf{52.91} & 68.81 & 45.00 & 65.73 & \textbf{71.89} & 51.45 & 63.83 \\
Fusion Only & 49.29 & 67.31 & 43.01 & \textbf{69.67} & 66.13 & 47.09 & 65.30 \\
Fusion + Reweighting & 52.53 & \textbf{69.13} & 44.47 & 67.05 & 70.30 & \textbf{55.29} & \textbf{69.98} \\
\multicolumn{8}{c}{\cellcolor[HTML]{E6E6E6}\textbf{LogRank}} \\
Forward & 52.23 & 60.40 & 45.79 & 58.23 & 65.03 & 47.44 & 59.45 \\
LEDOM & 46.10 & 57.52 & \textbf{47.01} & 53.89 & 59.84 & 42.13 & 67.01 \\
Reweighting Only & 51.72 & \textbf{67.25} & 45.89 & 64.22 & 71.22 & 49.38 & 60.99 \\
Fusion Only & 49.85 & 65.75 & 43.46 & \textbf{67.60} & 65.61 & 48.07 & 66.94 \\
Fusion + Reweighting & \textbf{52.47} & 66.90 & 45.95 & 64.12 & \textbf{73.60} & \textbf{52.97} & \textbf{69.70} \\
\multicolumn{8}{c}{\cellcolor[HTML]{E6E6E6}\textbf{Entropy}} \\
Forward & 50.55 & 64.64 & 42.19 & 67.85 & 63.97 & 61.47 & 72.52 \\
LEDOM & 37.47 & 60.86 & 37.75 & 51.93 & 46.31 & 39.91 & 62.89 \\
Reweighting Only & 50.27 & 69.81 & \textbf{42.84} & 70.64 & \textbf{70.30} & \textbf{63.45} & \textbf{75.31} \\
Fusion Only & \textbf{50.75} & 69.22 & 42.10 & \textbf{73.49} & 64.01 & 61.43 & 72.48 \\
Fusion + Reweighting & 50.68 & \textbf{69.95} & 42.77 & 72.07 & 70.21 & 63.38 & 75.25 \\
\multicolumn{8}{c}{\cellcolor[HTML]{E6E6E6}\textbf{LRR}} \\
Forward & 55.53 & 53.24 & 51.72 & 53.67 & 60.89 & 49.08 & 57.01 \\
LEDOM & 48.35 & 44.16 & 45.76 & 42.99 & 56.46 & 43.24 & 70.07 \\
Reweighting Only & \textbf{59.20} & 53.39 & \textbf{54.83} & 53.26 & 63.19 & 51.19 & 60.08 \\
Fusion Only & 55.08 & 57.07 & 50.11 & \textbf{61.20} & 64.77 & 57.59 & 72.53 \\
Fusion + Reweighting & 57.97 & \textbf{57.91} & 53.48 & 60.21 & \textbf{67.59} & \textbf{59.64} & \textbf{75.47} \\
\multicolumn{8}{c}{\cellcolor[HTML]{E6E6E6}\textbf{NTS}} \\
Forward & 78.18 & 71.05 & 74.88 & 77.08 & 78.99 & 58.47 & 68.35 \\
LEDOM & 68.71 & 61.26 & 67.26 & 67.76 & 70.86 & 61.18 & 54.27 \\
Reweighting Only & 78.72 & 71.98 & 75.70 & \textbf{80.42} & 81.75 & 58.51 & \textbf{73.88} \\
Fusion Only & \textbf{79.41} & 71.38 & \textbf{77.08} & 79.05 & 80.36 & 61.65 & 71.14 \\
Fusion + Reweighting & 79.01 & \textbf{72.01} & 76.35 & 80.07 & \textbf{82.25} & \textbf{64.10} & 73.68 \\
\bottomrule
\end{tabular*}
\caption{AUROC (\%) across five detectors. Bold indicates the best configuration per detector and subset.}
\label{tab:app-generalization}
\end{minipage}\par\vspace{7pt}
}]

\section{Supplementary Experiments}
\subsection{Generalizability of APP}
To further investigate the generalizability of APP, we extend the proposed probability fusion and LogRank reweighting mechanisms to five representative zero-shot detectors, including Likelihood, LogRank, Entropy, LRR, and NTS. We specifically select these detectors because they rely on a single surrogate language model, allowing us to directly replace the original forward model with LEDOM while keeping the detection metric unchanged. This setting enables us to examine whether the performance improvements can be attributed solely to the standalone detection capability of LEDOM.

For each detector, we consider five configurations: (1) Forward, which employs the original forward model; (2) LEDOM, which exclusively employs the reverse model; (3) Reweighting Only, which applies LogRank-based reweighting without probability fusion; (4) Fusion Only, which incorporates reverse probabilities without token reweighting; and (5) Fusion + Reweighting, which integrates both components. We evaluate all configurations on the HART and DetectRL benchmarks using AUROC as the evaluation metric.

As shown in Table~\ref{tab:app-generalization}, incorporating APP improves detection performance over the original forward-based detectors in 34 out of 35 experimental settings (97.14\%). Notably, all five detectors achieve consistent improvements across the three subsets of DetectRL. The most substantial improvement is observed for LRR on the PaLM subset, where the AUROC increases from 57.01\% to 75.47\%, corresponding to a gain of 18.46 percentage points. These improvements across different detection metrics, text domains, and source models demonstrate the generalizability of APP beyond the specific detection framework adopted in APP-DetectLLM.

    We further observe that replacing the forward
    model with LEDOM alone leads to performance
    degradation in 29 out of 35 settings, with AUROC
    scores falling below the random baseline in 15
    settings. Nevertheless, incorporating APP improves
    upon the original forward-based detectors in 14
    of these 15 settings. Moreover, APP outperforms
    both individual directional models in 33 out of 35
    settings.

\twocolumn[{
\begin{minipage}{\textwidth}
\centering
\captionsetup{type=table,skip=5pt}
\footnotesize
\setlength{\tabcolsep}{1pt}
\renewcommand{\arraystretch}{1.55}
\begin{tabular*}{\linewidth}{@{\extracolsep{\fill}}lccccccc@{}}
\toprule
\multirow{2}{*}{\textbf{Detector}}
 & \multicolumn{4}{c}{\cellcolor[HTML]{DCDEFC}\textbf{HART}}
 & \multicolumn{3}{c}{\cellcolor[HTML]{FFE3E1}\textbf{DetectRL}} \\
 & ArXiv & Essay & News & Writing & GPT & Claude & PaLM \\
\midrule
Likelihood & 51.22 / \textbf{53.42} & 62.34 / \textbf{64.89} & 44.59 / \textbf{47.69} & 59.76 / \textbf{63.14} & 65.82 / \textbf{67.78} & 46.94 / \textbf{52.96} & 59.69 / \textbf{68.72} \\
LogRank & 52.23 / \textbf{55.40} & 60.40 / \textbf{64.37} & 45.79 / \textbf{48.85} & 58.23 / \textbf{62.96} & 65.03 / \textbf{67.29} & 47.44 / \textbf{54.05} & 59.45 / \textbf{69.45} \\
Entropy & 50.55 / \textbf{54.11} & 64.64 / \textbf{67.07} & 42.19 / \textbf{46.55} & 67.85 / \textbf{70.59} & 63.97 / \textbf{65.96} & 61.47 / \textbf{65.10} & 72.52 / \textbf{78.70} \\
LRR & 55.53 / \textbf{60.63} & 53.24 / \textbf{60.69} & 51.72 / \textbf{54.12} & 53.67 / \textbf{61.61} & 60.89 / \textbf{64.17} & 49.08 / \textbf{56.80} & 57.01 / \textbf{68.67} \\
Fast-DetectGPT & 74.52 / \textbf{75.34} & 71.86 / \textbf{73.90} & 73.32 / \textbf{74.93} & 76.04 / \textbf{76.61} & 84.34 / \textbf{85.07} & 56.41 / \textbf{57.30} & \textbf{73.71} / 69.57 \\
Binoculars & 74.66 / \textbf{75.95} & 72.22 / \textbf{74.59} & 73.48 / \textbf{74.61} & 76.42 / \textbf{76.98} & 85.18 / \textbf{86.69} & 57.19 / \textbf{59.95} & \textbf{76.24} / 73.70 \\
IRM & \textbf{84.71} / 83.90 & 73.59 / \textbf{74.63} & \textbf{81.31} / 78.70 & \textbf{78.12} / 78.10 & 88.51 / \textbf{89.12} & \textbf{72.27} / 70.28 & 75.55 / \textbf{77.01} \\
NTS & \textbf{78.18} / 77.48 & \textbf{71.05} / 70.99 & 74.88 / \textbf{76.44} & 77.08 / \textbf{77.59} & 78.99 / \textbf{81.14} & 58.47 / \textbf{59.21} & 68.35 / \textbf{70.67} \\
\midrule
\textbf{APP-DetectLLM} & \textbf{86.25} / 83.69 & \textbf{78.94} / 77.49 & \textbf{81.35} / 78.66 & \textbf{80.10} / 76.65 & \textbf{90.68} / 89.91 & \textbf{73.84} / 68.94 & \textbf{83.70} / 73.76 \\
\bottomrule
\end{tabular*}
\caption{Effect of early tokens on AUROC (\%). Each cell reports AUROC with the first 50 tokens included (left) or excluded (right) from score aggregation. Both settings retain the full input. Bold indicates the higher score.}
\label{tab:exclude_first_50}
\end{minipage}\par\vspace{7pt}
}]

For instance, on the Claude subset, LRR achieves AUROC scores of 49.08\% and 43.24\% with the forward and reverse models, respectively, while integrating both directional signals through APP improves the AUROC to 59.64\%. These observations suggest that the effectiveness of APP cannot be explained solely by the standalone detection capability of LEDOM and further highlight the complementary nature of forward and reverse contextual information. However, the limited effectiveness of APP for Likelihood and LogRank on the News subset may be attributed to the weak discriminative ability of both directional models, whose individual AUROC scores fall below the random baseline.

Additionally, the relative contributions of probability fusion and LogRank reweighting vary across detection metrics and datasets. For example, probability fusion alone achieves the best performance for four out of five detectors on the Writing subset, while LogRank reweighting alone yields the highest AUROC for Entropy across all three subsets of DetectRL. These results suggest that different detection metrics exhibit varying degrees of sensitivity to reverse probability information and bidirectional ranking consistency. Overall, our findings demonstrate the broad applicability of APP and support the effectiveness of exploiting complementary bidirectional contextual information for zero-shot detection.

\newpage
\subsection{Effect of Early Tokens}
To investigate the contribution of early tokens to detection performance, we exclude the first 50 tokens from score aggregation while retaining them as contextual information for subsequent token probability estimation. As shown in Table~\ref{tab:exclude_first_50}, excluding early tokens consistently improves the performance of Likelihood, LogRank, Entropy, and LRR across all seven subsets. Fast-DetectGPT and Binoculars exhibit similar improvements on six of the seven subsets. These observations suggest that limited preceding context may reduce the discriminative value of early token statistics for conventional forward-only detectors.

In contrast, APP-DetectLLM exhibits performance degradation across all seven subsets when the first 50 tokens are excluded, with an average AUROC decrease of 3.68 percentage points and a maximum decrease of 9.94 percentage points on PaLM. This finding suggests that incorporating complementary information from subsequent context enables APP-DetectLLM to better exploit the discriminative information in early tokens, providing further empirical support for bidirectional probability modeling.

\clearpage

\twocolumn[{
    \begin{minipage}{\textwidth}
    \centering
    \small
    \setlength{\tabcolsep}{5pt}
    \renewcommand{\arraystretch}{1.15}
    \begin{tabular*}{\textwidth}{@{\extracolsep{\fill}}llcccc@{}}
    \toprule
    & &
    \multicolumn{2}{c}{\cellcolor[HTML]{DCDEFC}\textbf{APP-DetectLLM vs. Binoculars}} &
    \multicolumn{2}{c}{\cellcolor[HTML]{FFE3E1}\textbf{APP-DetectLLM vs. IRM}} \\
    \multirow{-2}{*}{\textbf{Benchmark}} &
    \multirow{-2}{*}{\textbf{Subset}} &
    $\Delta$AUROC & 95\% CI &
    $\Delta$AUROC & 95\% CI \\
    \midrule

    \multirow{4}{*}{HART}
    & ArXiv
    & \textbf{11.59} & $[9.83, 13.41]$
    & 1.54 & $[-0.53, 3.66]$ \\
    & Essay
    & \textbf{6.72} & $[5.21, 8.17]$
    & \textbf{5.35} & $[3.15, 7.51]$ \\
    & News
    & \textbf{7.87} & $[5.71, 9.87]$
    & 0.04 & $[-2.01, 2.23]$ \\
    & Writing
    & \textbf{3.68} & $[1.85, 5.56]$
    & 1.98 & $[-0.43, 4.46]$ \\
    \midrule

    \multirow{3}{*}{DetectRL}
    & GPT
    & \textbf{5.50} & $[3.84, 7.18]$
    & \textbf{2.17} & $[0.29, 4.00]$ \\
    & Claude
    & \textbf{16.65} & $[13.92, 19.33]$
    & 1.57 & $[-1.40, 4.46]$ \\
    & PaLM
    & \textbf{7.46} & $[5.18, 9.80]$
    & \textbf{8.15} & $[5.51, 10.66]$ \\
    \bottomrule
    \end{tabular*}
    \captionsetup{type=table,skip=5pt}
    \caption{AUROC improvements of APP-DetectLLM over
    Binoculars and IRM with 95\% paired bootstrap confidence
    intervals (CIs). All values are reported in percentage
    points. Improvements whose confidence intervals exclude
    zero are highlighted in \textbf{bold}.}
    \label{tab:bootstrap}
    \end{minipage}
    \par\vspace{8pt}
}]

\subsection{Statistical Reliability}
\label{sec:statistical_reliability}

To assess the statistical reliability of APP-DetectLLM,
we conduct a paired bootstrap analysis against Binoculars,
the underlying detection framework, and IRM, the strongest
overall baseline. For each subset, we perform 10,000
bootstrap resamples with replacement, preserving the
original class distribution and using identical sampling
indices across all three detectors. The 95\% confidence
intervals (CIs) for AUROC differences are estimated using
the 2.5th and 97.5th percentiles of the resulting bootstrap
distributions.

As shown in Table~\ref{tab:bootstrap}, APP-DetectLLM
consistently outperforms Binoculars across all seven
subsets, with AUROC improvements ranging from 3.68 to
16.65 percentage points. All corresponding confidence
intervals lie entirely above zero, providing statistical
support for the effectiveness of APP across both
benchmarks.

Compared with IRM, APP-DetectLLM achieves higher AUROC
scores across all seven subsets, with the confidence
intervals excluding zero on Essay, GPT, and PaLM.
The largest improvement is observed on PaLM, where
APP-DetectLLM surpasses IRM by 8.15 percentage points.
For the remaining four subsets, the confidence intervals
include zero, indicating greater uncertainty regarding
the observed improvements. All confidence intervals
are reported without adjustment for multiple comparisons.

\end{document}